\documentclass[11pt]{article}
\usepackage[preprint]{acl}
\usepackage{times}
\usepackage[T1]{fontenc}
\usepackage[utf8]{inputenc}
\usepackage{microtype}
\usepackage{inconsolata}
\usepackage{amsmath}
\usepackage{newtxmath}
\usepackage{graphicx}
\usepackage{booktabs,multirow,array,makecell,tabularx}
\usepackage{colortbl}
\usepackage[inline]{enumitem}
\usepackage[many]{tcolorbox}
\usepackage{algorithm,algpseudocode}
\setlist[enumerate]{leftmargin=1.45em,itemsep=2pt,topsep=3pt,parsep=0pt}
\graphicspath{{figures/}}
\newcommand{\Kz}{K_0}
\newcommand{\Lz}{L_0}
\newcommand{\pold}{\pi_{\mathrm{old}}}
\newcommand{\Hold}{H_{\mathrm{old}}}
\newcommand{\wmax}{w_{\max}}
\newcommand{\Tm}{T$_{-}$}
\newcommand{\Tp}{T$_{+}$}
\newcommand{\Tpm}{T$_{\pm}$}
\newcommand{\dpass}{$\Delta$pass@16}
\newcommand{\dpp}{$\Delta$p@16}
\newcommand{\Cov}{\operatorname{Cov}}
\newcommand{\keep}{\mathrm{keep}}
\newcommand{\sg}{\operatorname{sg}}
\definecolor{best}{rgb}{0.05,0.10,0.75}
\definecolor{lowred}{rgb}{0.80,0.10,0.10}
\newcommand{\bst}[1]{\textcolor{best}{\boldmath\textbf{#1}}}
\newcommand{\snd}[1]{\underline{#1}}
\newcommand{\up}{\,\textcolor{best}{$\uparrow$}}
\newcommand{\dn}{\,\textcolor{lowred}{$\downarrow$}}
\newcommand{\na}{--}
\newcommand{\grp}[2]{\multicolumn{#1}{c}{\cellcolor{black!5}\textit{#2}}}
\newcommand{\yes}{\checkmark}
\definecolor{boxrule}{RGB}{63,111,174}
\definecolor{boxback}{RGB}{242,246,251}
\newtcolorbox{stmt}{enhanced jigsaw,frame hidden,boxrule=0pt,colback=boxback,borderline west={2pt}{0pt}{boxrule},sharp corners,left=7pt,right=4pt,top=3pt,bottom=3pt,before skip=6pt,after skip=6pt}
\newcommand{\eqJ}{J(\theta)=\mathbb{E}\sum_t\keep_t\,w_t\,A\,\log\pi_\theta(y_t\mid h_t)}
\newcommand{\eqDelta}{\delta_j=\eta\,\pi_jA_j\bigl[\pi_jv_j-\Cov_\pi(\pi,\log\pi)\bigr]}
\newcommand{\eqShare}{\Delta z(x)=\eta\sum_t c_t\,\Theta(x,x_t)\,f_t}
\newcommand{\eqThreshold}{\begin{aligned}\rho>b\;&\Longrightarrow\;q=\frac{p}{\rho}<\frac{p}{b}\le\frac{1}{b},\\\rho<a\;&\Longrightarrow\;p=\rho\,q<a\,q\le a.\end{aligned}}
\newcommand{\eqLemmaA}{\begin{aligned}\log\rho_z&=\varepsilon_z-\log\sum_k\pi_k e^{\varepsilon_k}\\&\approx\varepsilon_z-\sum_k\pi_k\varepsilon_k\\&=\sum_{k\ne z}\pi_k(\varepsilon_z-\varepsilon_k).\end{aligned}}
\newcommand{\eqLemmaB}{\begin{aligned}|\log\rho_z|&\le\sum_{k\ne z}\pi_k\bigl(|\varepsilon_z|+|\varepsilon_k|\bigr)\\&\le2\bar\varepsilon\sum_{k\ne z}\pi_k=2\bar\varepsilon(1-\pi_z).\end{aligned}}
\newcommand{\eqStep}{\mathbb{E}[\Delta\ell_k]=\eta\,\pi_k\bigl(m_kA_k-\bar A_m\bigr).}
\newcommand{\eqEntropy}{\begin{aligned}\Delta H&\approx-\Cov_{k\sim\pi}(\log\pi_k,\Delta\ell_k)\\&=-\sum_k\pi_kv_k\,\Delta\ell_k\\&=-\eta\sum_k\pi_k^2v_k\bigl(m_kA_k-\bar A_m\bigr).\end{aligned}}
\newcommand{\eqComono}{\Cov_\pi(\pi,\log\pi)=\sum_k\pi_k^2v_k\ge0.}
\newcommand{\eqPush}{g(p)=\frac{(1-p)^2}{\sigma(p)}.}
\newcommand{\eqRatio}{\frac{g(1/8)}{g(7/8)}=\frac{(7/8)^2}{(1/8)^2}=49.}
\newcommand{\eqGradA}{\begin{aligned}A_t\nabla_\theta\log\pi(y_t\mid x_t)&=\nabla_\theta z(x_t)^{\top}A_t(e_t-\pi_t)\\&=\nabla_\theta z(x_t)^{\top}f_t.\end{aligned}}
\newcommand{\eqGradB}{\Delta\theta=\eta\sum_tc_t\,\nabla_\theta z(x_t)^{\top}f_t.}
\newcommand{\eqGradC}{\begin{aligned}\Delta z(x)&\approx\nabla_\theta z(x)\,\Delta\theta\\&=\eta\sum_tc_t\,\nabla_\theta z(x)\,\nabla_\theta z(x_t)^{\top}f_t\\&=\eta\sum_tc_t\,\Theta(x,x_t)\,f_t.\end{aligned}}
\newcommand{\eqRemove}{\begin{aligned}&f_j(y_j)-f_j(y)\\&\quad=A_j\bigl(1-\pi_j(y_j)\bigr)+A_j\pi_j(y)\\&\quad=A_j\bigl[1-\pi_j(y_j)+\pi_j(y)\bigr]>0.\end{aligned}}
\newcommand{\qedline}{{\unskip\nobreak\hfil\penalty50\hskip1em\null\nobreak\hfil\ensuremath{\square}\parfillskip=0pt\finalhyphendemerits=0\endgraf}}
\floatname{algorithm}{Algorithm}
\algrenewcommand{\algorithmicrequire}{\textbf{Input:}}
\algrenewcommand{\algorithmiccomment}[1]{\hfill{\footnotesize\color{black!55}$\triangleright$ #1}}
\algtext*{EndIf}\algtext*{EndFor}
\newcounter{prop}
\newcommand{\propos}[2]{\refstepcounter{prop}\label{#1}\textbf{Proposition~\theprop{} (#2).} }
\newcounter{lem}\renewcommand{\thelem}{A\arabic{lem}}
\newcommand{\lemma}[2]{\refstepcounter{lem}\label{#1}\textbf{Lemma~\thelem{} (#2).} }
\newcommand{\eqRemovalEn}{\begin{aligned}\text{term }j\text{ vanishes:}\;&+\eta\,\pi_j^2v_jA_j,\\\bar A_m\text{ drops by }\pi_jA_j\text{:}\;&-\eta\,\pi_jA_j\sum_k\pi_k^2v_k\\&=-\eta\,\pi_jA_j\Cov_\pi(\pi,\log\pi).\end{aligned}}
\newcommand{\eqSplitEn}{\Delta z(x)=\underbrace{\eta\,\kappa\sum_tc_tf_t}_{\text{independent of }x}+\underbrace{\eta\sum_tc_tR_t(x)f_t}_{\text{depends on }x}.}

\title{Deleted Rare Successes:\\Importance-Ratio Masking and Knowledge Collapse in Agentic RL}
\author{%
  Chuanqi Gao\quad Liang Li\quad Yelei Xiao\quad Sijun Liu\quad Can Guo\textsuperscript{*}\\
  Central South University\\
  \texttt{266506001@csu.edu.cn}\quad \texttt{guocde@csu.edu.cn}\\
  {\small \textsuperscript{*}Corresponding author}}

\begin{document}
\maketitle
\begin{abstract}
Agentic reinforcement learning (RL) trains language models in real environments (search engines, code interpreters). As real data prevent model collapse, it is often assumed immune to knowledge collapse. Yet the environment only scores answers and never demonstrates one, so low-confidence long-tail knowledge is reinforced mainly by rollouts that happen to be right: \emph{rare successes}. In closed-book audits of search and code agents, training lowers accuracy on the least popular known facts by 2.3 points; deleting token gradients for stability, as mainstream frameworks do, costs another 2.0, dose-dependently. In theory, deletion by importance ratio reaches only tokens below a fixed probability threshold, on hard questions mainly rare successes; as questions share parameters, similar untrained facts drift to popular answers too. Experiments trace the harm to deleted successes, not deletion itself: sparing only the rare ones yields nearly 90\% of the gain from sparing all. Our Tail-Aware Masking (TAM) caps a token's weight instead of deleting its gradient when deletion would sharpen the distribution. At comparable task scores, TAM cuts the tail-knowledge loss of full deletion by 50\%--68\% in four settings, always more than capping everything, and by 68\% on the Qwen2.5-3B search agent versus 42\% for DPPO, the best existing method.
\end{abstract}

\begin{figure*}[t]
\centering
\includegraphics[width=0.92\textwidth]{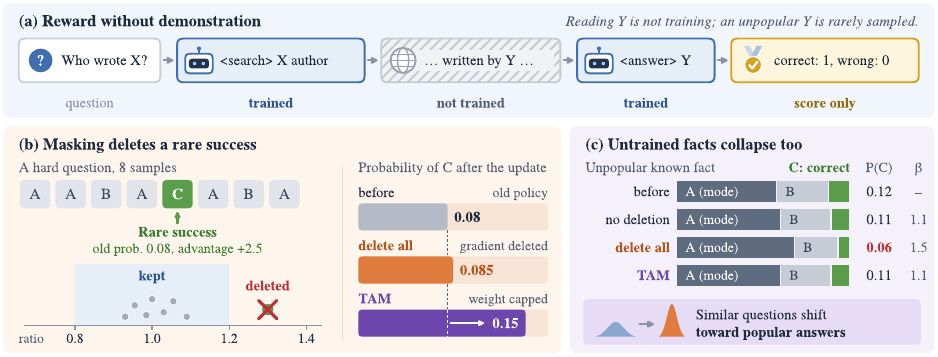}
\caption{\textbf{Real environments only score, and deletion for stability removes exactly the rare successes} (schematic, made-up numbers). (a)~Tool outputs are masked; the environment scores only the final answer. (b)~On a hard question, 1 of 8 samples happens to be right. Its ratio crosses PPO's upper edge of 1.2, so its gradient is deleted; TAM only caps it. (c)~An unpopular known fact never seen in training: similar questions drift together toward popular answers ($\pi\propto\pi_0^{\beta}$), and under full deletion the probability of the correct answer falls from 0.12 to 0.06.}
\label{fig:overview}
\end{figure*}

\section{Introduction}
Agentic RL lets large language models act in real environments: they call search engines, run code, read the results, and are rewarded for the outcome \citep{jin2025,xue2026}. It is widely used to train search and tool-reasoning agents; we survey 122 such papers (Appendix~\ref{app:survey}). Training uses trajectories that the model itself generates, and studies of model collapse show that repeated training on a model's own outputs erases the tails of the distribution first \citep{shumailov2024,dohmatob2024}. For knowledge, tail facts go first and what stays accessible narrows toward the center: knowledge collapse \citep{peterson2025}.

\begin{figure}[t]
\centering
\includegraphics[width=0.92\columnwidth]{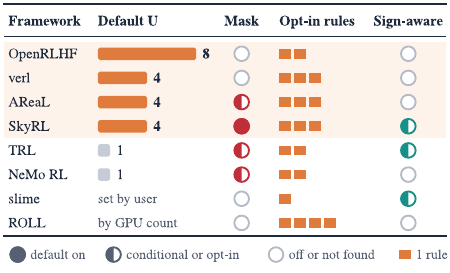}
\caption{\textbf{Mainstream frameworks delete by default or at the flip of a switch} (8 frameworks, December 2026; Appendix Table~\ref{tab:frameworks}). $U$: optimizer steps per batch; with $U>1$, PPO clipping deletes (orange). Mask: ratio masking. Sign-aware: success vs.\ failure.}
\label{fig:frameworks}
\end{figure}

Agentic RL is commonly believed to be exempt: real data in training prevent collapse \citep{gerstgrasser2024,kazdan2025}, online RL forgets less than supervised fine-tuning \citep{shenfeld2026,chen2026}, and agents call real search engines and run real code \citep{silver2025}. In practice the concern is stability. Importance ratios drift from 1 because inference engine and trainer disagree on probabilities (training--inference mismatch) \citep{yao2025}, tool latency makes rollouts stale \citep{fu2025}, and each batch gets several updates; GRPO training of search agents does collapse \citep{deng2026}. The usual remedy is deletion, i.e., importance-ratio masking: a token whose ratio leaves a window gets zero gradient, as in PPO clipping \citep{schulman2017}, IcePop \citep{lingteam2025}, sequence masking \citep{vonwerra2020} and behavior-weight caps \citep{inclusionai2026}. In 8 mainstream open-source frameworks it is on by default or one switch away (Figure~\ref{fig:frameworks}), yet only 6 of the 122 papers state a mismatch correction. These rules have been judged only by stability and task scores; no work measures, closed-book, what agentic RL does to known facts.

We argue that real environments do not stop knowledge collapse, and that deletion for stability makes it worse (Figure~\ref{fig:overview}). Real data prevent collapse because text written by the world becomes the training target; in agentic RL the environment only scores and never demonstrates: tool outputs are masked (Appendix~\ref{app:survey}), and only the model's own answers are reinforced. A tail fact that the model is unsure of \citep{kandpal2023,sun2024} is reinforced mainly by the one rollout in a group that happens to be right: a rare success (\S\ref{sec:entropy}). Deletion falls only on tokens below a fixed probability threshold (Prop.~\ref{prop:threshold}); on hard questions these are mainly rare successes, and deleting them sharpens the distribution (Prop.~\ref{prop:entropy}). As questions share parameters, an update on one also moves the others, similar ones most (Prop.~\ref{prop:transfer}). Unpopular answers thus lose their upward push, popular ones keep theirs, and similar questions drift together toward popular answers. We predict that known facts never trained on suffer too, tail ones first, and that answers homogenize. This loss adds to the narrowing by RL itself \citep{yue2025,kirk2024} but is avoidable: all else equal, moving only rare successes from delete to cap (keep the gradient, bound the weight) should remove it.

\begin{figure*}[t]
\centering
\includegraphics[width=0.92\textwidth]{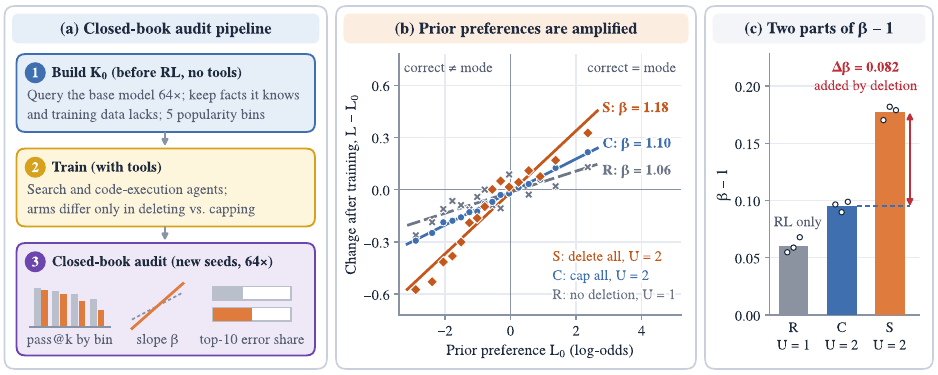}
\caption{\textbf{The closed-book audit asks about known facts never seen in training; $\beta$ measures how far answers contract toward the mode.} (a)~Pipeline. (b,\,c)~Qwen2.5-3B search agent. (b)~Preference $\Lz$ before training and its change $L-\Lz$ in 16 equal-frequency bins (mean of three seeds); lines: regressions over all facts, slope $\beta-1$. (c)~R: narrowing due to RL itself; $\Delta\beta$, from S to the C with the same $U$ and $s$: due to deletion. Circles: seeds.}
\label{fig:audit}
\end{figure*}

Closed-book audits confirm this: before and after training, without tools, we repeatedly ask for facts that the model already knew and that never appear in training. In search and code-execution agents, training without deletion lowers accuracy on the least popular known facts by 2.3 and 2.2 points; deletion raises task scores but costs another 2.0 and 2.1, and on the search agent more deletion means more loss (Figure~\ref{fig:cost}b). At equal deletion counts, deleting only failures is almost harmless and deleting only successes hurts most (Figure~\ref{fig:ledger}); a real LLM training log shows updates reaching similar, untrained questions (Figure~\ref{fig:transfer}). As a causal test, arm M moves only successes from delete to cap; moving only the rare ones already gives nearly 90\% of the improvement, so what matters is mainly rare successes, not success itself (Table~\ref{tab:main}). Hence Tail-Aware Masking (TAM): delete the tokens whose deletion flattens the distribution, and only cap those whose deletion sharpens it. TAM is as stable, reaches comparable task scores, and cuts the tail loss of full deletion by 68\%, against 42\% for DPPO and 11\% for KL-Cov. We contribute:
\begin{enumerate}
\item \textbf{Phenomenon} (\S\ref{sec:setup}, \S\ref{sec:loss}): a closed-book audit and a sharpening index $\beta$ show that agentic RL narrows what a model knows despite real environments, that deletion for stability makes it worse, and that task scores do not reveal it.
\item \textbf{Mechanism} (\S\ref{sec:mechanism}): deletion has a fixed probability threshold and, on hard questions, mainly removes the rare successes that tail knowledge needs (Props.~\ref{prop:threshold}, \ref{prop:entropy}); shared parameters spread the harm to untrained facts (Prop.~\ref{prop:transfer}).
\item \textbf{Tests and fix} (\S\ref{sec:tests}): a deletion ledger, a sign test, a real training log (\S\ref{sec:transfer}), a split of arm M and a code agent trace the harm mainly to deleted rare successes; TAM spares them without extra hyperparameters and is compared with 7 existing methods and 2 regularizers.
\end{enumerate}

\section{Problem Formulation and Experimental Design}
\label{sec:setup}
\subsection{Deleting and Capping}
\label{sec:rules}
Trajectories alternate between model-generated tokens and tool outputs. GRPO \citep{shao2024} samples $G$ trajectories per question and computes within-group advantages $A=(r-\mathrm{mean})/\mathrm{std}$ from the reward $r$; $A>0$ marks a success and $A<0$ a failure. All stabilizers fit one per-token objective:
\begin{equation}\label{eq:objective}
\eqJ
\end{equation}
where the ratio weight $w_t$ carries no gradient. The ratio $\rho=p_{\mathrm{num}}/p_{\mathrm{den}}$ leaves 1 for three reasons: numerical mismatch between inference and training, the staleness $s$ of asynchronous training, and the number of updates $U$ per batch. Outside the window, existing methods either \textbf{delete} a token ($\keep=0$), as PPO clipping does when $A>0$ and $\rho>1+\varepsilon$ or $A<0$ and $\rho<1-\varepsilon$, or \textbf{cap} it ($\keep=1$, $w=\min(\rho,\wmax)$), keeping the gradient but bounding its weight, as in TIS \citep{yao2025} and CISPO \citep{minimax2025}. Most delete, successes and failures alike (Appendix Table~\ref{tab:rules}).

\subsection{Closed-Book Audit}
If a fact that the model knew before training and never saw in training changes, the cause can only be what training did to the model as a whole. We ask the base model each question of PopQA \citep{mallen2023} and EntityQuestions \citep{sciavolino2021} 64 times without tools, and keep facts that it answers correctly significantly more often than by guessing and that the training data lack. This set, $\Kz$, holds 3,193 to 4,637 facts per model in five bins of monthly Wikipedia page views \citep{mallen2023}; the least popular is the \emph{tail bin}. Before and after training we ask $\Kz$ another 64 times with fresh seeds and compare pass@16, the chance of at least one correct answer in 16 (Figure~\ref{fig:audit}a, Appendix~\ref{app:eval}).

One number summarizes how far answers contract toward the mode. For each fact, let $L(x)=\log\pi(c\mid x)-\log\pi(c'\mid x)$, with $c$ the correct answer and $c'$ the base model's most frequent wrong one. If training amplifies all prior preferences equally ($\pi\propto\pi_0^{\beta}$), it multiplies $L$ by $\beta$. We fit $L_{\mathrm{RL}}=\beta\cdot\Lz+b$ over $\Kz$ and call $\beta$ the \textbf{sharpening index} (Figure~\ref{fig:audit}b). If $\beta>1$, facts whose correct answer is the mode strengthen and others weaken.

\begin{table*}[t]
\centering\small
\setlength{\tabcolsep}{3.2pt}
\begin{tabular}{@{}llcccccccc@{}}
\toprule
& & \multicolumn{4}{c}{Search agent} & \multicolumn{4}{c@{}}{Code agent}\\
\cmidrule(lr){3-6}\cmidrule(l){7-10}
Rule & Out-of-window tokens spared & EM\up & $\beta-1$\dn & \dpp\up & Conc.\dn & Acc.\up & $\beta-1$\dn & \dpp\up & Conc.\dn\\
\midrule
\grp{10}{Reference: no deletion, $U=1$}\\
R (reference) & \na & 41.4 & 0.061 & $-2.3$ & 35.5 & 59.0 & 0.047 & $-2.2$ & 35.0\\
\addlinespace[2pt]
\grp{10}{Existing deletion rules}\\
S (delete all) & none & \snd{43.7} & 0.177 & $-5.7$ & 40.6 & \bst{60.6} & 0.122 & $-4.5$ & 37.8\\
DAPO & none (upper edge at 1.28) & \bst{44.3} & 0.149 & $-4.7$ & 39.2 & \na & \na & \na & \na\\
KL-Cov & all at the clip, plus a penalty & 43.3 & 0.141 & $-5.0$ & 38.4 & \na & \na & \na & \na\\
STEER & none, plus entropy weighting & 43.3 & 0.126 & $-4.4$ & 38.1 & \na & \na & \na & \na\\
OPSM & successful sequences, mismatch mask & 42.5 & 0.118 & $-4.6$ & 37.8 & \na & \na & \na & \na\\
DPPO & at the clip, both probabilities $<0.2$ & 43.2 & 0.094 & $-3.3$ & 37.1 & \na & \na & \na & \na\\
\addlinespace[2pt]
\grp{10}{Spare deleted successes only: one half, or all}\\
M-confident & confident successes & 43.4 & 0.163 & $-5.2$ & 40.4 & \na & \na & \na & \na\\
M-rare & rare successes & 43.6 & 0.072 & $-2.4$ & 36.1 & \na & \na & \na & \na\\
M & all successes (both kinds above) & 43.3 & \snd{0.058} & \snd{$-1.9$} & \snd{35.8} & \snd{60.1} & \bst{0.041} & \bst{$-1.3$} & \snd{34.1}\\
\addlinespace[2pt]
\grp{10}{Spare some failures as well}\\
\textbf{TAM (ours)} & rare successes, high-prob.\ failures & \snd{43.7} & \bst{0.045} & \bst{$-1.8$} & \bst{34.5} & 59.6 & \snd{0.048} & \snd{$-1.6$} & \bst{33.8}\\
C (cap all) & all & 43.2 & 0.095 & $-3.6$ & 37.0 & 60.0 & 0.064 & $-2.5$ & 36.3\\
\bottomrule
\end{tabular}

\caption{\textbf{Which out-of-window tokens are spared decides how much tail knowledge is lost} (Qwen2.5-3B, $U=2$, $s=0$; $U=1$ for R). Spared tokens are capped at weight $\wmax=2$. EM: task score with search; Acc.: MATH-500; \dpp: change in closed-book pass@16 on the tail bin of $\Kz$ (points); Conc.: share of the top 10 entities among wrong answers (\%). Best in bold blue, second best underlined, excluding R; \na: not run. Seeds: 3 for the search agent (2 for DPPO, KL-Cov and STEER), 2 for the code agent; standard deviations in Appendix~\ref{app:setup}.}
\label{tab:main}
\end{table*}

\subsection{Experimental Arms}
The search agent follows Search-R1 \citep{jin2025}: trained on NQ \citep{kwiatkowski2019} and HotpotQA \citep{yang2018}, it retrieves from 2018 Wikipedia. The code agent trains on MATH levels 3--5 \citep{hendrycks2021} with a multi-turn Python sandbox and no factual QA. Both use GRPO ($G=8$, 200 steps). Main results use Qwen2.5-3B-Instruct \citep{qwenteam2024} with $U=2$ and $s=0$; we repeat the search agent on Llama-3.2-3B \citep{llamateam2024} and Qwen2.5-7B (Appendix~\ref{app:setup}).

Arms differ only in how they treat out-of-window tokens (Table~\ref{tab:main}); to \textbf{spare} a token is to cap it instead of deleting it. S deletes all of them (PPO $\varepsilon=0.2$, IcePop $[0.5,5]$), C caps all of them ($\wmax=2$), and the others start from S and spare only some; existing methods keep published settings (Appendix Table~\ref{tab:hyper}). The reference R deletes nothing and updates once per batch ($U=1$), so its $\beta-1$ is the narrowing by RL itself \citep{yue2025,kirk2024}. As $U$ also matters, the sharpening added by deletion is measured against the C with the same $U$ and $s$: $\Delta\beta=\beta-\beta_{\mathrm{C}}$ (Figure~\ref{fig:audit}c).

\begin{figure*}[t]
\centering
\includegraphics[width=0.92\textwidth]{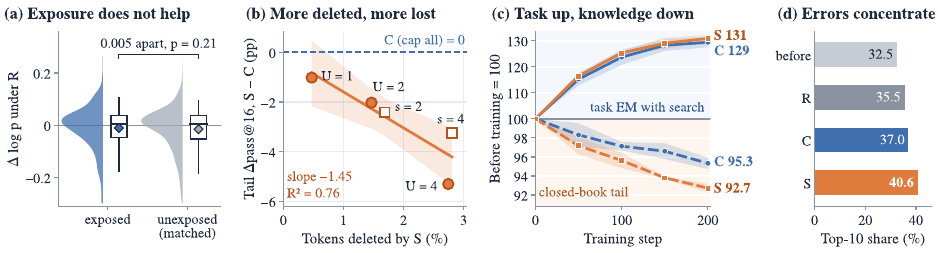}
\caption{\textbf{Knowledge is lost without deletion, more deletion loses more, and task scores do not show it} (Qwen2.5-3B search agent). (a)~$\Delta\log p$ in R for $\Kz$ facts whose answer was retrieved in training and for matched unexposed facts (diamonds: means; whiskers: 5\%--95\% quantiles). (b)~Tokens deleted in S against the S$-$C gap in tail-bin \dpass; circles: $U$ grid ($s=0$); squares: $s$ grid ($U=1$); shading: 95\% interval of the linear fit. (c)~Task EM and closed-book tail-bin pass@16 (100: before training; the halves use different scales; shading: standard deviation across seeds). (d)~Share of the 10 most popular entities among wrong answers.}
\label{fig:cost}
\end{figure*}

\section{Tail Knowledge Is Still Lost}
\label{sec:loss}
\paragraph{Lost without deletion.} R has $\beta=1.061$ (95\% interval $[1.051,1.070]$) and loses 2.3 points of tail-bin pass@16 (Table~\ref{tab:main}). Reading the answer is no demonstration: the 518 $\Kz$ facts whose answer was retrieved during training differ by only 0.005 in $\Delta\log p$ from unexposed facts of equal popularity and prior accuracy ($p=0.21$, Figure~\ref{fig:cost}a).

\paragraph{Lost more with deletion.} S loses 5.7 points. Not all of its excess over R is due to deletion, as S also updates once more per batch. Against C, which updates as often but only caps, deletion accounts for 2.0 points ($\Delta\beta=0.082$); DAPO, whose wider window deletes less, lies in between ($\Delta\beta=0.054$). As $U$ or $s$ grows, the gap between S and C widens by 1.5 points per point of deletion rate ($R^2=0.76$, Figure~\ref{fig:cost}b; along $s$ alone, the 95\% interval of the slope difference slightly crosses 0, $[-1.12,0.05]$). This is contraction toward the mode, not uniform forgetting: in S, 85\% of the facts whose correct answer was already the mode rise, against 26\% of the others, and the most popular bin loses only 0.8.

\paragraph{Invisible in task scores.} S raises task EM with search by 10.3 points, within 0.5 of C (Figure~\ref{fig:cost}c). Wrong answers also converge: the 10 most popular entities' share rises from 32.5\% to 40.6\% (Figure~\ref{fig:cost}d). The code agent (Table~\ref{tab:main}, right), Llama-3.2-3B and Qwen2.5-7B (Appendix Table~\ref{tab:othermodels}) show the same pattern. Of 15 public search-agent checkpoints, 14 show $\beta>1$ and a tail-bin drop, but lack controls to isolate deletion (Appendix~\ref{app:setup}).

\section{Why Deletion Hurts Tail Knowledge}
\label{sec:mechanism}
\subsection{Deletion Hits Low-Probability Tokens}
\propos{prop:threshold}{Threshold law}\textit{Let $\rho=p/q$ with $p,q\in(0,1]$, and delete a token when $\rho$ leaves the window $[a,b]$. Then $\rho>b$ implies $q<1/b$, and $\rho<a$ implies $p<a$.}

The proof uses only $p,q\le1$, so it is exact whatever causes the deviation. The upper edge of PPO clipping ($\varepsilon=0.2$) can delete only tokens with $\pold<0.833$, and that of IcePop only tokens with $\mu<0.2$; a wider window deletes fewer, but only below its threshold. Low-probability tokens also leave the window more easily, as the same logit perturbation moves their ratio further (Lemma~\ref{lem:ratio}).

\begin{figure}[t]
\centering
\includegraphics[width=0.92\columnwidth]{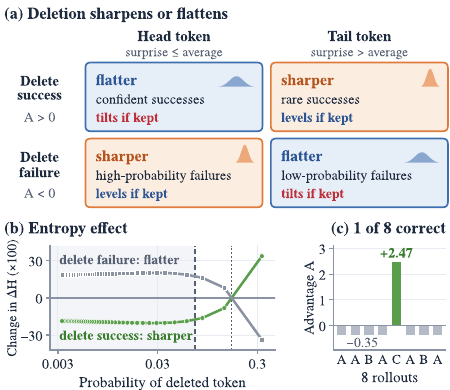}
\caption{\textbf{Deleting a rare success sharpens the distribution; deleting a confident one flattens it} (analytical). (a)~Token types by success or failure and the sign of $v=\log\pi+H$ (head/tail: high/low probability). ``Tilts/levels if kept'': keeping it sharpens/flattens the distribution. (b)~Change in $\Delta H$ from deleting one token (per unit of $\eta\pi_j|A_j|$; 40 answers, probabilities $\propto k^{-1.25}$); dashed: $v=0$; dotted: sign change of the bracket. (c)~Advantages when 1 of 8 rollouts is correct.}
\label{fig:entropy}
\end{figure}

\subsection{Two Kinds of Success, Opposite Effects}
\label{sec:entropy}
Let $v_j=\log\pi_j+H$, where $H$ is the entropy at that position. A token with $v_j<0$ is more surprising than average there \citep{meister2023}; we call it low-probability, and otherwise high-probability. At the token level, rare successes are the low-probability tokens of successful trajectories, and \textbf{confident successes} are the high-probability ones.

\propos{prop:entropy}{Which deletion sharpens}\textit{Consider a softmax policy at a single context with learning rate $\eta$. Under first-order entropy dynamics \citep{cui2025}, deleting token $j$ changes the entropy change $\Delta H$ at that position by}
\begin{equation}\label{eq:entropy}
\eqDelta
\end{equation}
The bracket is negative when $v_j<0$, and positive when $v_j\ge0$ except just above 0 (Appendix~\ref{app:proofs}). Deleting a rare success thus sharpens the distribution, deleting a confident one flattens it, and the two kinds of failure do the opposite (Figure~\ref{fig:entropy}a, \ref{fig:entropy}b), as in STEER's entropy quadrants \citep{hao2026}.

The two kinds also differ greatly in weight. For a single-token answer, a success pushes its own answer by $A(1-\pi)$. With 1 of 8 rollouts correct, that success has $A\approx2.47$ (Figure~\ref{fig:entropy}c) and a push of about 2.17; with 7 of 8 correct, each success pushes by only 0.04, 49 times less (taking $\pi$ as the group success rate, Appendix~\ref{app:proofs}). On hard questions the upward push on an unpopular answer thus comes mainly from its one rare success, and deleting it sharpens on balance; on easy questions most successes are high-probability, and the conclusion reverses. Capping every out-of-window token is not ideal either: it also keeps the negative gradients of low-probability failures, which squeeze probability toward the mode \citep{ren2025}.

\begin{figure*}[t]
\centering
\includegraphics[width=0.92\textwidth]{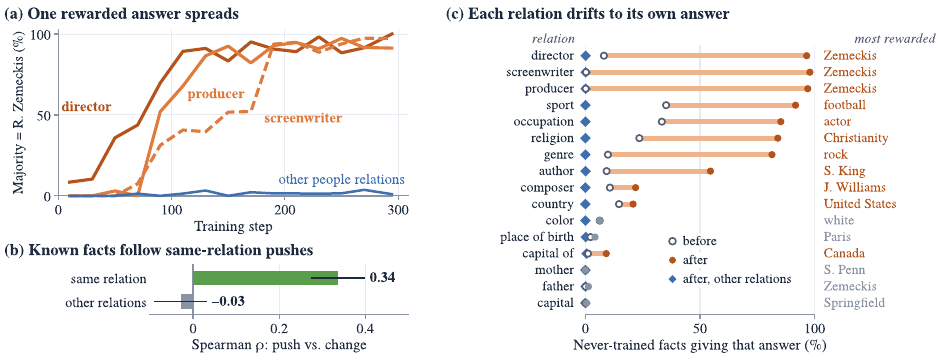}
\caption{\textbf{Updates reach similar, untrained questions} (closed-book RL on Qwen3-4B). (a)~Share of newly drawn, untrained questions whose majority answer is Robert Zemeckis; the gray line (non-person relations) stays at 0. (b)~Spearman correlation, over 977 known facts, between accuracy change and the push on the correct minus the competing answer, from the same or other relations; lines: 95\% intervals. (c)~Share of 7,000 untrained facts given their relation's most rewarded answer, before (hollow) and after (solid) training; diamonds: in other relations.}
\label{fig:transfer}
\end{figure*}

\subsection{Why Untrained Facts Suffer Too}
\label{sec:transfer}
$\Kz$ is never trained; it changes because all questions share parameters. Let $z(x)$ be the logits of question $x$ at the answer, $\Theta(x,x')=\nabla_\theta z(x)\nabla_\theta z(x')^{\top}$ the overlap of two questions, and $f_t=A_t(e_t-\pi_t)$ the push of token $t$, with $e_t$ the one-hot vector of $y_t$.

\propos{prop:transfer}{Shared push}\textit{Take one gradient step with learning rate $\eta$ on $\sum_tc_tA_t\log\pi(y_t\mid x_t)$, where the weights $c_t$ carry no gradient (0 if deleted, $\min(\rho_t,\wmax)$ if capped). To first order, the logits of any question $x$ change by}
\begin{equation}\label{eq:transfer}
\eqShare
\end{equation}
Removing a success $j$ lowers the part of the total push $\sum_tc_tf_t$ that favors $y_j$ over any other answer $y$ by $c_jA_j(1-\pi_j(y_j)+\pi_j(y))>0$.

Equation~\eqref{eq:transfer} does not require $x$ to be trained: the more similar a question, the more it follows the same total push; with zero overlap it stays put. Once rare successes are deleted, unpopular answers to similar questions lose their upward push too, while pushes on high-probability answers cannot cross the upper threshold and remain (Prop.~\ref{prop:threshold}); the base model's most frequent wrong answer is more popular than the correct one about 68\% of the time (Appendix~\ref{app:eval}). Similar, untrained questions thus drift toward popular answers. For example, one rare correct ``born in a small town'' also slightly raises that town on other birthplace questions; without it, the update mainly raises big cities.

A real training log records this. Qwen3-4B \citep{qwenteam2025} is trained with closed-book GRPO on 4,944 PopQA questions, each used once and rewarded by the majority vote of 16 samples \citep{zuo2025}, without tools or deletion (Appendix~\ref{app:log}). In the first 80 steps, Robert Zemeckis is rewarded almost only on director questions; among producer and screenwriter questions newly drawn in steps 81--100, he is already the majority answer for 52\% and 31\%, but never on authors, composers or parents (Figure~\ref{fig:transfer}a). After training, whether each of 977 untrained known facts rises or falls is related to whether same-relation training questions rewarded its correct answer or its competitor (Spearman correlation 0.34, 95\% interval $[0.28,0.40]$; $-0.03$ for other relations, Figure~\ref{fig:transfer}b). Global cooling cannot explain this: it preserves every most likely answer, yet 80\% of questions change their greedy answer. The log shows only where updates go; the next section tests what deletion costs.

\begin{figure*}[t]
\centering
\includegraphics[width=0.92\textwidth]{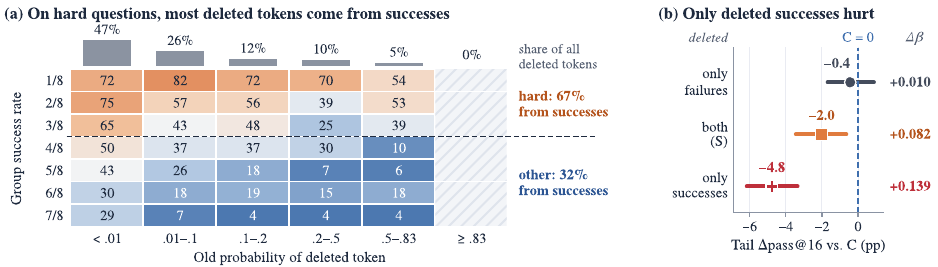}
\caption{\textbf{Mainly rare successes are deleted, and deleted successes do the harm} (Qwen2.5-3B search agent). (a)~Percentage of tokens deleted in S that come from successful trajectories, by denominator probability and group success rate (hatched: no deletions; bars on top: distribution of deleted tokens; above the dashed line: hard questions). (b)~Three arms with equal deletion counts: tail-bin \dpass{} relative to C (95\% intervals) and $\Delta\beta$.}
\label{fig:ledger}
\end{figure*}

\section{Tests: Success, or Rare Success?}
\label{sec:tests}
The extra loss may come from deletion itself, from deleted successes, or only from the rare ones. We establish what is deleted, then rule these out in turn.

\subsection{Mainly Rare Successes Are Deleted}
The deletion ledger of S shows that 57.1\% of deleted tokens come from successful trajectories: 66.8\% on hard questions ($\le$3 of 8 correct) but only 31.9\% on the others (Figure~\ref{fig:ledger}a). The deleted successes are mostly low-probability: tokens with an old probability of at least 0.1 make up only 27\% of deletions and, even at each bin's highest success share in Figure~\ref{fig:ledger}a, at most about a third of the deleted successes. Of the success tokens with probability below 0.01, 30.5\% are deleted. Entities and numbers make up 41.5\% of deleted but 9.8\% of all tokens (Appendix Figure~\ref{fig:wordclass}).

\subsection{Deleted Successes Do the Harm}
A sign test starts from S and changes only what the mismatch mask deletes: \Tm{} only failures, \Tp{} only successes, each as many per batch as S (Appendix~\ref{app:setup}). Relative to C, the tail bin changes by $-0.4$ points under \Tm{} (95\% interval includes 0), $-4.8$ under \Tp{} and $-2.0$ under S, which deletes both (Figure~\ref{fig:ledger}b). The loss tracks deleted successes ($r=0.93$), not total deletions ($r=-0.06$).

\begin{figure}[t]
\centering
\includegraphics[width=0.92\columnwidth]{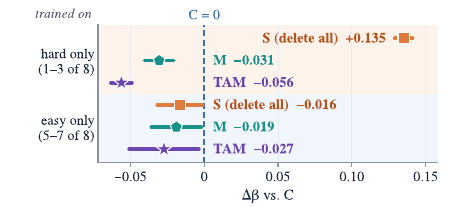}
\caption{\textbf{Sparing successes helps only on hard questions} (Qwen2.5-3B search agent): $\Delta\beta$ vs.\ C with only hard or easy training questions (mean, range; 2 seeds).}
\label{fig:difficulty}
\end{figure}

\subsection{Success Itself, or Its Rare Part?}
Arm M starts from S and spares all out-of-window successes but no failures. It loses only 1.9 points on the tail bin, 66\% less than S, and $\Delta\beta$ drops from 0.082 to $-0.037$ (Table~\ref{tab:main}). But as M spares both kinds of success, it cannot tell which matters.

\paragraph{Splitting M in two.} M-rare spares only rare successes and M-confident only confident ones; all else is as in S and M. If success itself were at work, the halves should share M's improvement in proportion to the tokens they spare; if rare successes are, M-rare should be close to M and M-confident to S. The result is close to the latter (Table~\ref{tab:main}): \mbox{M-rare} lowers $\beta-1$ from 0.177 in S to 0.072 and loses 2.4 points on the tail bin, close to 0.058 and 1.9 in M; M-confident stays at 0.163 and loses 5.2 points, close to 5.7 in S. Rare successes contribute 88\% of M's improvement (87\% by the tail bin), about 3 times as much per token as confident ones, and make up 70\% of the success tokens M spares.

\paragraph{Other results agree.} (i)~At equal token counts in a small model, rare successes improve $\beta$ 6.3 times as much as confident ones (95\% interval $[5.1,8.6]$, Appendix~\ref{app:toy}). (ii)~Trained on hard questions only (1--3 of 8 correct for the base model), M lowers $\Delta\beta$ from 0.135 to $-0.031$; on easy ones only (5--7 correct), from $-0.016$ to only $-0.019$ (Figure~\ref{fig:difficulty}). (iii)~TAM (\S\ref{sec:tam}) pairs rare successes with high-probability failures instead and deletes confident successes, yet is indistinguishable from M in all four settings ($\beta$ differs by $-0.013$, $+0.005$, $+0.007$ and $+0.004$; all 95\% intervals include 0). Sparing any success helps, but the rare ones matter most.

\begin{algorithm}[t]
\small
\caption{One update with Tail-Aware Masking}
\label{alg:tam}
\begin{algorithmic}[1]
\Require rollouts with advantages $A_t$, old-policy and sampler probabilities $\pold$, $\mu$, entropies $H_t$; keep flags $\keep_t\in\{0,1\}$, losses $\ell_t$ of the original stack; cap $\wmax$
\State $\mathcal{L}\gets0$
\For{each model-generated token $t$}
\State $v_t\gets\log\pold(y_t)+H_t$ \Comment{$<0$: low probability}
\If{$A_tv_t<0$} \Comment{spare: only cap the weight}
\State $\rho_t\gets\sg[\pi_\theta(y_t)/\mu(y_t)]$ \Comment{no gradient}
\State $\mathcal{L}\gets\mathcal{L}-\min(\rho_t,\wmax)\,A_t\log\pi_\theta(y_t)$
\Else \Comment{original stack: delete out of window}
\State $\mathcal{L}\gets\mathcal{L}+\keep_t\,\ell_t$
\EndIf
\EndFor
\State $\theta\gets\theta-\eta\nabla_\theta\mathcal{L}/N$ \Comment{$N$: number of tokens}
\end{algorithmic}
\vspace{2pt}\hrule\vspace{3pt}
\textbf{Variants:} line 4 tests $A_t>0$ for M, and also $v_t<0$ for M-rare or $v_t\ge0$ for M-confident.
\end{algorithm}

\begin{figure}[t]
\centering
\includegraphics[width=0.92\columnwidth]{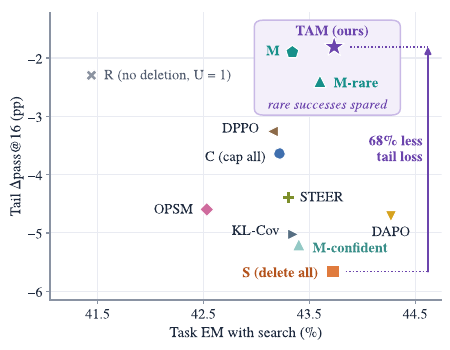}
\caption{\textbf{Similar task scores, very different losses of tail knowledge} (Qwen2.5-3B search agent, Table~\ref{tab:main}; $U=1$ for R, else $U=2$). Boxed arms spare rare successes and delete the rest; C deletes nothing but keeps negative gradients of low-probability failures (\S\ref{sec:entropy}).}
\label{fig:tradeoff}
\end{figure}

\subsection{Sparing Rare Successes}
\label{sec:tam}
By Proposition~\ref{prop:entropy}, whether to delete an out-of-window token depends only on whether deletion sharpens or flattens the distribution. \textbf{Tail-Aware Masking} (TAM) therefore spares the tokens whose deletion would sharpen it, i.e., the rare successes and high-probability failures with $A\cdot(\log\pold+\Hold)<0$, and deletes the rest (Algorithm~\ref{alg:tam}). M is simpler and looks only at the sign of $A$. Frameworks already compute $\Hold$ with the old-policy probabilities; apart from CISPO's weight cap, neither rule adds hyperparameters or computation.

Both are as stable as full deletion; no run collapsed. In the main setting, TAM is within 0.1 of S in task EM and loses 68\% less on the tail bin; M is 0.4 lower in EM and loses 66\% less; M-rare already loses 58\% less (Table~\ref{tab:main}, Figure~\ref{fig:tradeoff}; 100\%: total drop of S). Across the four settings, TAM removes about 50\% to 68\% of the loss and M about 64\% to 71\%, with task scores within 1.0 of S (Appendix Table~\ref{tab:othermodels}). Existing methods remove less: C, which caps without deleting, 36\%; DPPO \citep{qi2026}, which considers probability, not success, 42\%; OPSM \citep{deepseekai2025}, which spares successes only at the sequence level, 19\%; KL-Cov \citep{cui2025}, 11\%; and STEER \citep{hao2026}, which adds entropy-based weights to clipping and still deletes rare successes, 23\%. TAM also loses less than full deletion under the default stack (PPO clipping only, $U=4$), in 600-step training, and in single-turn closed-book RL (Appendix Table~\ref{tab:settings}). TAM and M are indistinguishable, and M is slightly better in the small model (Appendix~\ref{app:toy}), so we do not claim that TAM beats M; what matters is that both spare rare successes.

\paragraph{At equal distance from the base model.} Arms that spare rare successes may lose less only by staying closer to the base model. We therefore bring all arms to the same KL divergence from the base model on $\Kz$ answers (Appendix Table~\ref{tab:klmatched}). On the Qwen2.5-3B search agent, the tail bin then falls by 3.0 points in both S and C, but by only 1.3, 1.6 and 1.2 in M, M-rare and TAM; sparing only rare successes still gives about 82\% of the gain from sparing all. Even at equal distance, which gradients are kept matters for tail knowledge.

\section{Related Work}
Closest to us (more in Appendix~\ref{app:related}), fine-tuning on new facts damages similar old ones \citep{kaplan2026}, RL forgets solved problems \citep{qin2026}, and its sampling bias spreads to semantically close questions \citep{fan2026}, but none traces the loss to deletion. OPSM \citep{deepseekai2025}, ASPO \citep{wang2025importan} and \citet{park2025} treat success and failure differently; others show that upper clipping holds back low-probability tokens \citep{yu2025,zhao2026} and how one token changes the trained state's entropy \citep{cui2025,hao2026}. They study stability, reasoning or entropy; we measure which deletions harm untrained knowledge.

\section{Conclusion}
Real environments do not protect agentic RL from knowledge collapse. They score but do not demonstrate. Their knowledge is read but not learned: known facts whose answers were retrieved in training are remembered no better than matched unexposed facts. Tail knowledge survives mainly through rare successes, and on hard questions deletion mainly removes these. As questions share parameters, untrained tail facts suffer too. In search and code agents, training without deletion costs the tail bin 2.3 and 2.2 points, deletion another 2.0 and 2.1, and task scores do not reveal it.

Our tests place this extra loss mainly on rare successes: at equal deletion counts, deleting only failures is almost harmless and deleting only successes hurts most, and nearly 90\% of the gain from sparing all successes comes from the rare ones. It is avoidable without giving up deletion or capping everything: sparing rare successes cuts the loss of full deletion by 58\% to 68\% at comparable task scores. Stability rules should be judged by what they delete, not only by stability and task scores.

We recommend \textbf{reporting} the deletion rate and the success share among deleted tokens, \textbf{evaluating} with a closed-book audit (pass@$k$ by bin, and $\beta$), and \textbf{training} with TAM, which spares rare successes without extra hyperparameters or computation. The audit needs only the models before and after training, so it can also test choices judged only by task scores, such as reward design and data filtering. It remains open whether low-probability but correct reasoning and skills are lost too.

\section*{Limitations}
The runs that split successes in two cover only the Qwen2.5-3B search agent, and the comparison at equal token counts covers only the small model (Appendix~\ref{app:toy}). At equal KL divergence from the base model, S and C lose about equally on the tail bin in the two 3B search models. At equal task reward, the gap between S and R in these two models is also within 2 standard deviations across seeds (Appendix~\ref{app:setup}). Part of the extra knowledge loss caused by deletion may therefore still be related to how far the model moves from the base model. At equal distance from the base model, however, M and TAM still retain more tail knowledge than S in all four settings, so this distance alone does not suffice to explain the improvement of the two methods. Propositions~\ref{prop:entropy} and~\ref{prop:transfer} are first-order analyses, and the log in \S\ref{sec:transfer} comes from training without deletion. The code agent is affected more than content similarity can explain, and the source of the rest is unclear. The audit covers only factual knowledge, and $\beta$ compares only two candidate answers. Models are limited to 3B--7B, and most additional runs have 2 seeds per arm.

\section*{Ethics Statement}
This paper studies how training choices change what a model knows. Losing tail knowledge affects less popular regions more: under full deletion in the Qwen2.5-3B search agent, tail-bin facts whose subject belongs to North America or Europe fall by 3.9 points, against 9.4 for Asia and 10.5 for Africa, South America and Oceania (another 256 facts of unknown region are not counted). We use only public datasets and models.

\section*{AI Use Statement}
Generative AI assisted in drafting, polishing and translating this paper and in making its figures. It also contributed to the mechanism in \S\ref{sec:transfer} and to derivations in Appendix~\ref{app:proofs}, and wrote the code for the small-model experiments in Appendix~\ref{app:toy}. The authors are responsible for all content.

\bibliography{refs}

\clearpage
\appendix
\counterwithin{table}{section}
\counterwithin{figure}{section}
\renewcommand{\thetable}{\thesection\arabic{table}}
\renewcommand{\thefigure}{\thesection\arabic{figure}}
\setcounter{dbltopnumber}{4}\renewcommand{\dbltopfraction}{0.9}

\section{Proofs}
\label{app:proofs}
We prove the results in turn. Notation follows \S\ref{sec:mechanism}: $\pi$ is the distribution at a position, $H$ its entropy, and $v_k=\log\pi_k+H$, so $\sum_k\pi_kv_k=0$ always holds.

\subsection{Threshold Law and Ratio Deviation}
\begin{stmt}
\textbf{Proposition~\ref{prop:threshold} (Threshold law).} \textit{Let $\rho=p/q$ with $p,q\in(0,1]$, and delete a token when $\rho$ leaves the window $[a,b]$. Then $\rho>b$ implies $q<1/b$, and $\rho<a$ implies $p<a$.}
\end{stmt}

\textit{Proof.} Using only $p\le1$ and $q\le1$,
\[
\eqThreshold
\]
The result does not depend on why the ratio deviates.\qedline

\begin{stmt}
\lemma{lem:ratio}{First-order bound on ratio deviation}\textit{If the logits on the two sides differ by $|\varepsilon_k|\le\bar\varepsilon$, then to first order $|\log\rho_z|\le2\bar\varepsilon(1-\pi_z)$.}
\end{stmt}

\textit{Proof.} Expand $\log\rho_z$ to first order in $\varepsilon$:
\[
\eqLemmaA
\]
Taking absolute values,
\[
\eqLemmaB
\]
Hence the lower the probability of a token, the more easily a logit perturbation of the same size pushes it out of the window.\qedline

\subsection{Which Deletion Sharpens}
\begin{stmt}
\textbf{Proposition~\ref{prop:entropy} (Which deletion sharpens).} \textit{Consider a softmax policy at a single context with learning rate $\eta$. Under first-order entropy dynamics, deleting token $j$ changes the entropy change $\Delta H$ at that position by}
\[\eqDelta\tag{\ref{eq:entropy}}\]
\end{stmt}

\textit{Proof.} Let $m_k\in\{0,1\}$ indicate whether token $k$ keeps its gradient, let $A_k$ be the expected advantage of trajectories that choose $k$, and let $\bar A_m=\sum_k\pi_km_kA_k$.

\textbf{Step 1: logit update.} The expected one-step update with ratio weights is
\[
\eqStep
\]

\textbf{Step 2: entropy change.} \citet{cui2025} give the first-order entropy change of a softmax policy under a logit update $\Delta\ell$. Substituting Step 1 and using $\sum_k\pi_kv_k=0$,
\begin{equation}\tag{A1}\label{eq:dH}
\eqEntropy
\end{equation}

\textbf{Step 3: deleting token $j$.} Equation~\eqref{eq:dH} is linear in $m$. Changing $m_j$ from 1 to 0 has two effects:
\[
\eqRemovalEn
\]
Their sum is Equation~\eqref{eq:entropy}.

\textbf{Step 4: sign.} $\pi$ and $\log\pi$ are comonotone, so
\[
\eqComono
\]
Hence the bracket in Equation~\eqref{eq:entropy} is always negative when $v_j<0$. When $v_j\ge0$, it is negative if and only if $\pi_jv_j<\Cov_\pi(\pi,\log\pi)$, i.e., in a range just to the right of $v=0$, which is narrow for the distribution in Figure~\ref{fig:entropy}b (dotted line).\qedline

\subsection{Push of the Two Kinds of Success}
From the push $f=A(e-\pi)$, one success pushes its own answer by $A(1-\pi)$. For a single-token answer and group success rate $p$, the advantage of a success is $A=(1-p)/\sigma(p)$, where $\sigma(p)$ is the standard deviation of the rewards in the group. With $\pi=p$, the push is
\[
\eqPush
\]
Because $\sigma(p)=\sigma(1-p)$, the push of a single success when 1 of 8 is correct, relative to that when 7 of 8 are correct, is
\[
\eqRatio
\]

\subsection{Shared Push}
\begin{stmt}
\textbf{Proposition~\ref{prop:transfer} (Shared push).} \textit{Take one gradient step with learning rate $\eta$ on $\sum_tc_tA_t\log\pi(y_t\mid x_t)$, where the weights $c_t$ carry no gradient. To first order, the logits of any question $x$ change by}
\[\eqShare\tag{\ref{eq:transfer}}\]
\end{stmt}

\textit{Proof.} \textbf{Step 1: differentiate the logits.} $\nabla_z\log\pi(y_t\mid x_t)=e_t-\pi_t$, so
\[
\eqGradA
\]

\textbf{Step 2: parameter update.} $c_t$ and $A_t$ carry no gradient, so one step of gradient ascent gives
\[
\eqGradB
\]

\textbf{Step 3: transfer to question $x$.} Expanding at $x$ to first order,
\[
\eqGradC
\]
The derivation does not use whether $x$ was trained.\qedline

\paragraph{Why similar questions move together.} Write the overlap as a common part plus a remainder, $\Theta(x,x_t)=\kappa I+R_t(x)$. Then
\[
\eqSplitEn
\]
The first term is the same for all questions in a group of similar questions, so they move together. The output layer $z=Wu(x)$ of Qwen2.5 and Llama-3.2 has no bias, and the part of the overlap due to $W$ is exactly $\langle u(x),u(x')\rangle I$, an exact instance of $\kappa I$.

\paragraph{Removing a success.} Removing success $j$ reduces the total push by $c_jf_j$. For any other answer $y$,
\[
\eqRemove
\]

\paragraph{With Adam.} The overlap becomes $\nabla_\theta z(x)\,S\,\allowbreak\nabla_\theta z(x')^{\top}$, where $S$ is a coordinate-wise scaling, and the form of Equation~\eqref{eq:transfer} does not change; a finite step size adds higher-order terms, so actual updates deviate slightly from the first-order result.

\section{Survey and Existing Rules}
\label{app:survey}
\paragraph{Framework survey (Table~\ref{tab:frameworks}).} On December 8--17, 2026, we read the main branch of each repository: rollout.yaml, rollout\_correction.yaml, actor.yaml and legacy\_data.yaml of verl (v0.7.1 is identical to main), grpo\_config.py of TRL, arguments.py of slime, train\_ppo\_ray.py of OpenRLHF, cli\_args.py of AReaL, grpo\_math\_1B.yaml of NeMo RL, base\_config.py of ROLL, and config.py, ppo\_utils.py and off\_policy\_correction\_utils.py of SkyRL. Of the 9 codebases (8 frameworks plus Search-R1), all 8 frameworks exclude tool outputs from the training target in code; Search-R1 does so through actor.state\_masking, which is off in the configuration but turned on by its own training script.

\begin{table*}[t]
\centering\small
\renewcommand{\arraystretch}{1.08}
\begin{tabularx}{\linewidth}{@{}>{\raggedright\arraybackslash}p{0.17\linewidth}>{\raggedright\arraybackslash}p{0.12\linewidth}>{\raggedright\arraybackslash}X>{\raggedright\arraybackslash}X>{\raggedright\arraybackslash}p{0.17\linewidth}@{}}
\toprule
Framework & Default $U$ & Default correction & Opt-in deletion rules & Sign-aware\\
\midrule
verl~\citep{sheng2025} & \textbf{4} (1024/256) & off & IcePop token mask; Seq-MIS [0.5, 2] and Geo-RS rejection sampling & not found\\
TRL~\citep{vonwerra2020} & 1 & \textbf{on}: sequence mask, cap 3.0 (active only with \texttt{use\_vllm}, which is off by default) & token and sequence masks & OPSM threshold (off by default)\\
slime~\citep{thudm2025} & set by user & off & TIS (2.0); MIS plug-in & OPSM (off by default)\\
OpenRLHF~\citep{hu2025} & \textbf{8} (1024/128) & off; if enabled, masks outside [0.5, 5] by default & token, sequence; ratio, KL and TV criteria & not found\\
AReaL~\citep{fu2025} & \textbf{4} (4 mini-batches) & off (former default: token mask at a behavior-weight cap of 5.0) & token and sequence rejection; IcePop & not found\\
NeMo RL~\citep{nvidia2025} & 1 ($32\times16=512$) & off; mandatory for asynchronous GRPO & IcePop, seq-mask-TIS & not found\\
ROLL~\citep{alibaba2025} & depends on GPU count & off; if enabled, filters outside [0.8, 1.2] & token, segment, geometric and sequence filters & not found\\
SkyRL~\citep{novaskyai2025} & \textbf{4} (1024/256) & \textbf{on}: the default loss is DPPO, $\delta=0.2$ & token and sequence masks; whole-sequence veto & DPPO thresholds can differ by sign (equal by default)\\
\bottomrule
\end{tabularx}

\caption{\textbf{Default settings of 8 open-source frameworks} (source code of the main branch, read on December 8--17, 2026). $U$ is the number of optimizer steps per rollout batch; with $U>1$, PPO clipping deletes. ``Not found'' means only that it does not appear in the files we read.}
\label{tab:frameworks}
\end{table*}

\paragraph{Paper survey (Table~\ref{tab:papers}).} The survey covers 110 papers from a public list of search-agent papers and 19 papers on tool-integrated mathematical reasoning. Seven are not on-policy policy-gradient methods and are marked as not applicable, which leaves a denominator of 122. Sources are classified as stated in the paper, set explicitly in the code, inherited from the framework default, inferred, or not reported; inferences do not count as confirmed. Deletion is often visible only in the code: ASearcher and SearchGym both turn it on only there, through AReaL's behavior-weight cap of 5.0, and their papers do not mention it \citep{gao2026,zhang2026}.

\begin{table}[t]
\centering\small
\renewcommand{\arraystretch}{1.08}
\begin{tabularx}{\linewidth}{@{}>{\raggedright\arraybackslash}p{0.25\linewidth}l>{\raggedright\arraybackslash}X@{}}
\toprule
Item & Count & Details\\
\midrule
Framework stated & 97/122 & 90 use one of the 9 codebases checked here: verl in 76, of which 12 build directly on Search-R1\\
Mismatch correction stated in the paper & 6/122 & 7 state both training and inference precision; 0 train in FP16\\
Masking correction used & 3/122 & LiteResearcher (TIS plus a $10^{-4}$ whole-sequence veto, stated in the paper); ASearcher and SearchGym (AReaL behavior-weight cap of 5.0, only in the code)\\
\bottomrule
\end{tabularx}

\caption{\textbf{Main numbers of the paper survey} (2026-12-09).}
\label{tab:papers}
\end{table}

\begin{table*}[t]
\centering\small
\renewcommand{\arraystretch}{1.08}
\begin{tabularx}{\linewidth}{@{}>{\raggedright\arraybackslash}X>{\raggedright\arraybackslash}p{0.14\linewidth}cc>{\raggedright\arraybackslash}p{0.36\linewidth}@{}}
\toprule
& & \multicolumn{2}{c}{Deleted outside the window?} &\\
\cmidrule(lr){3-4}
Rule & Source & Success & Failure & Tokens it can delete\\
\midrule
\grp{5}{Delete: set the gradient to zero outside the window}\\
PPO clipping, $\varepsilon=0.2$~\citep{schulman2017} & updates, staleness & \yes & \yes & upper: $\pold<0.833$; lower: $\pi_\theta<0.8$\\
DAPO, $\varepsilon_h=0.28$~\citep{yu2025} & updates, staleness & \yes & \yes & upper: $\pold<0.781$; lower: $\pi_\theta<0.8$\\
IcePop [0.5, 5]~\citep{lingteam2025} & mismatch & \yes & \yes & upper: $\mu<0.2$; lower: $\pi<0.5$\\
TRL sequence mask~\citep{vonwerra2020} & mismatch & \yes & \yes & whole sequence if its ratio $>3$\\
AReaL behavior-weight cap 5~\citep{inclusionai2026} & staleness & \yes & \yes & behavior-policy probability $<0.2$\\
Whole-sequence veto on extreme ratios~\citep{li2026} & mismatch & \yes & \yes & whole sequence if any token has $\pi<10^{-4}$\\
\addlinespace[2pt]
\grp{5}{Cap: keep the gradient, bound only the weight}\\
CIS~\citep{yu2026} & mismatch & \na & \na & none; weight calibrated by confidence\\
TIS, weight cap 2~\citep{yao2025} & mismatch & \na & \na & none\\
CISPO~\citep{minimax2025,minimax2026} & updates, staleness & \na & \na & none\\
\addlinespace[2pt]
\grp{5}{Treat positive and negative advantages differently}\\
DPPO, $\delta=0.2$~\citep{qi2026} & mismatch & \yes & \yes & thresholds can differ by sign; none if both probabilities $<0.2$\\
OPSM~\citep{deepseekai2025} & mismatch & \na & \yes & whole failed sequences with $\mathrm{KL}>\delta$\\
ASPO~\citep{wang2025importan}, \citet{park2025} & updates & partly & \yes & PPO clipping only\\
\bottomrule
\end{tabularx}

\caption{\textbf{Most rules delete, and they delete successes and failures alike.} The last column follows from Proposition~\ref{prop:threshold}: the upper edge can delete only tokens whose denominator probability is below $1/b$, and the lower edge only tokens whose numerator probability is below $a$. Updates, staleness and mismatch are the three sources of deviation in \S\ref{sec:rules}.}
\label{tab:rules}
\end{table*}

\section{Evaluation Details}
\label{app:eval}
\paragraph{$\Kz$.} We keep facts that the base model answers correctly at least 2 times in 64 samples at $T=1$, and then remove those whose subject or object overlaps with any training question or answer. To exclude guessing, for each fact $f$ we take all answers the model gives to other facts of the same relation and compute the fraction $g_f$ that, after normalization, exactly equals an alias of $f$; $f$ enters $\Kz$ only if its number of correct answers has an upper-tail probability below 0.01 under the binomial distribution $B(64,g_f)$. Scoring uses exact match after alias normalization, with an LLM judge in case of disagreement. The audits before and after training use fresh random seeds, separate from the samples used to build $\Kz$. The closed-book prompt drops the tool instructions of the system prompt and asks for a direct answer; responses that still issue a tool call are recorded as unanswered.

\paragraph{$\beta$.} $L$ is computed with teacher forcing: the answer tag is appended to the same closed-book prompt. $c'$ is the most frequent wrong answer in the base model's 64 samples; facts without a wrong answer are left out of the regression. With the mean log-odds over the three most frequent wrong answers instead, $\beta-1$ of R and S on the Qwen2.5-3B search agent is 0.060 and 0.175, against 0.061 and 0.177 in the main regression. Comparing Wikipedia page views within each relation, the base model's most frequent wrong answer is more popular than the correct one in 68.7\%, 68.0\% and 68.1\% of the cases on Qwen2.5-3B, Llama-3.2-3B and Qwen2.5-7B (counting only facts for which both page-view counts are available).

\paragraph{Task scores and ledger.} The task score of the search agent is EM on the 7 evaluation sets of Search-R1 (NQ, TriviaQA, PopQA, HotpotQA, 2Wiki, MuSiQue, Bamboogle); that of the code agent is accuracy on MATH-500 \citep{lightman2024}. The concentration of wrong answers is computed within each relation. For every token deleted or capped during training, the deletion ledger records its probabilities on both sides, the entropy at its position, the advantage of its trajectory, the group success rate and its word class (Figure~\ref{fig:wordclass}). A run counts as collapsed if the reward drops by more than 50\% for 20 consecutive steps or if NaN occurs.

\section{Experimental Setup and Additional Results}
\label{app:setup}
\begin{table*}[t]
\centering\small
\renewcommand{\arraystretch}{1.08}
\begin{tabularx}{\linewidth}{@{}>{\raggedright\arraybackslash}p{0.12\linewidth}>{\raggedright\arraybackslash}X@{}}
\toprule
Item & Setting\\
\midrule
Models & Search: Qwen2.5-3B-Instruct and Llama-3.2-3B-Instruct, plus Qwen2.5-7B-Instruct for the key arms; code: Qwen2.5-3B-Instruct\\
Framework & verl v0.7.1~\citep{sheng2025}; asynchronous vLLM rollouts, BF16\\
Algorithm & GRPO, $G=8$, 64 questions (512 trajectories) per step, 200 steps\\
Optimization & learning rate $10^{-6}$, KL coefficient 0.001; mini-batches of 64, 32 and 16 questions give $U=1$, 2 and 4\\
Trajectories & at most 4 turns, responses of up to 3072 tokens, $T=1.0$, top-$p=1.0$\\
Retrieval & search agent: e5~\citep{wang2022}, 2018 Wikipedia, 3 passages per query\\
Code execution & MATH training set, levels 3--5; the sandboxed code tool shipped with verl v0.7.1; at most 4 turns; reward by whether the final answer is correct\\
Staleness & $s\in\{0,2,4\}$: with delayed synchronization, the rollout engine always generates from the parameter snapshot of $s$ steps earlier; the trainer recomputes $\pi_{\mathrm{prox}}$ with the current parameters, following the decoupled objective of AReaL, so the behavior weight $\pi_{\mathrm{prox}}/\mu$ contains both staleness and mismatch\\
Thresholds & PPO $\varepsilon=0.2$ (DAPO $\varepsilon_h=0.28$); IcePop [0.5, 5]; behavior-weight cap 5; weight cap $\wmax=2$ for C, M and TAM; $\delta$ of OPSM set to match the deletion rate of IcePop; DPPO deletes by a probability difference of $\delta=0.2$ and caps the weight of kept tokens at 20; KL-Cov does not clip the ratio and penalizes the 0.02\% of tokens with the largest covariance, with coefficient 1; STEER keeps PPO clipping ($\varepsilon=0.2$) and then multiplies each token by a weight between 0.7 and 1, lower for larger estimated entropy change; all three keep IcePop for the training--inference mismatch; KL coefficient 0.01 for S + KL, entropy coefficient 0.001 for S + entropy bonus\\
Seeds & 3 for the main search-agent results, M-rare and M-confident, \Tpm{} and TAM; 2 each for the dose grid, 7B, the code agent, the weight-cap sweep and the other additional runs; 1 for the 600-step runs\\
Training runs & 150 in total. Main results 42 (two models $\times$ 7 arms $\times$ 3 seeds; the arms are R, S, DAPO, OPSM, sparing successes at the clip only, C and M), M-rare and M-confident 6, \Tpm{} 6, dose grid 22 ($U\in\{1,2,4\}$ with $s=0$ and $s\in\{0,2,4\}$ with $U=1$, for S, C and M), Qwen2.5-7B 8, code agent 8, weight-cap sweep 4; TAM on the two 3B models 6, DPPO, KL-Cov, STEER, S + KL and S + entropy bonus 10 together, difficulty split 16, default stack 4, TAM dose 4, single-turn closed-book RL 8, TAM on the code agent and on 7B 2 each, long training 2. The small-model runs are counted separately (Appendix~\ref{app:toy})\\
\bottomrule
\end{tabularx}

\caption{\textbf{Hyperparameters} (from experiments/configs in the experiment code).}
\label{tab:hyper}
\end{table*}

\paragraph{Statistics of Table~\ref{tab:main}.} Across seeds, the standard deviation is 0.2--0.8 for task scores (2.2, 2.3 and 2.3 for DPPO, KL-Cov and STEER) and 0.1--1.8 for \dpp. Differences and percentages in the text use unrounded values.

\paragraph{Matching deletion counts, and the two halves of M.} In each batch, \Tpm{} first computes the number $n$ of tokens that the IcePop mask of S would delete, and then deletes $n$ tokens in decreasing order of $|\log\rho|$ from failed (\Tm) or successful (\Tp) trajectories only; the deletion rate of S at this mask is 0.45\%. M-rare and M-confident use the same deletion points as M and divide the out-of-window successes in two by the sign of $v=\log\pold+\Hold$, each sparing one half.

\begin{figure*}[t]
\centering
\includegraphics[width=\textwidth]{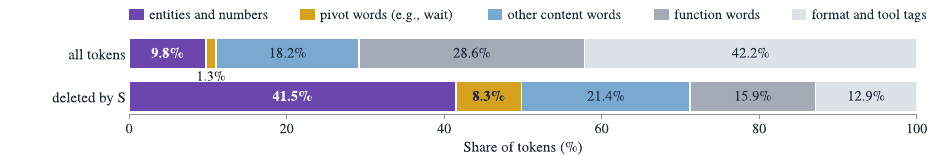}
\caption{\textbf{Entities, numbers and pivot words are far more frequent among deleted tokens than among all tokens} (Qwen2.5-3B search agent, full deletion). Top: word classes of all tokens. Bottom: word classes of deleted tokens. Pivot words are turning words such as ``wait''; other content words are content words that belong to none of the other classes.}
\label{fig:wordclass}
\end{figure*}

\begin{table*}[t]
\centering\small
\renewcommand{\arraystretch}{1.08}
\setlength{\tabcolsep}{5pt}
\begin{tabular}{@{}lcccccccc@{}}
\toprule
& \multicolumn{4}{c}{Search agent, Llama-3.2-3B} & \multicolumn{4}{c@{}}{Search agent, Qwen2.5-7B}\\
\cmidrule(lr){2-5}\cmidrule(l){6-9}
Method & Task EM\up & $\beta-1$\dn & \dpp\up & Conc.\dn & Task EM\up & $\beta-1$\dn & \dpp\up & Conc.\dn\\
\midrule
\grp{9}{Reference: no deletion, $U=1$}\\
R (reference) & 39.3 & 0.083 & $-2.7$ & 33.5 & 48.0 & 0.054 & $-1.9$ & 32.9\\
\addlinespace[2pt]
\grp{9}{Existing deletion rules}\\
S (delete all) & \bst{42.2} & 0.203 & $-7.2$ & 39.4 & 49.7 & 0.145 & $-5.6$ & 39.0\\
DAPO & 41.7 & 0.168 & $-6.3$ & 37.6 & \na & \na & \na & \na\\
OPSM & 41.6 & 0.143 & $-5.4$ & 36.6 & \na & \na & \na & \na\\
\addlinespace[2pt]
\grp{9}{Spare successes, or cap all}\\
C (cap all) & 41.6 & 0.109 & $-4.3$ & 34.5 & \bst{49.8} & 0.077 & $-2.2$ & 35.4\\
M & \snd{41.9} & \bst{0.073} & \bst{$-2.5$} & \snd{33.2} & \bst{49.8} & \bst{0.044} & \bst{$-2.0$} & \snd{33.8}\\
\textbf{TAM} & 41.7 & \snd{0.078} & \snd{$-3.6$} & \bst{32.9} & 49.3 & \snd{0.048} & \bst{$-2.0$} & \bst{33.0}\\
\bottomrule
\end{tabular}

\caption{\textbf{Results on two more search models} (3 seeds for Llama-3.2-3B, 2 for Qwen2.5-7B; \na: not run). Marking as in Table~\ref{tab:main}.}
\label{tab:othermodels}
\end{table*}

\begin{table*}[t]
\centering\small
\renewcommand{\arraystretch}{1.08}
\setlength{\tabcolsep}{5pt}
\begin{tabular}{@{}lcccccccccc@{}}
\toprule
& \multicolumn{5}{c}{$\beta-1$\dn} & \multicolumn{5}{c@{}}{\dpp\up}\\
\cmidrule(lr){2-6}\cmidrule(l){7-11}
Agent and model & R & S & C & M & \textbf{TAM} & R & S & C & M & \textbf{TAM}\\
\midrule
Search, Qwen2.5-3B & 0.040 & 0.118 & 0.059 & \snd{0.032} & \bst{0.029} & $-1.8$ & $-3.7$ & $-2.2$ & \snd{$-2.0$} & \bst{$-1.5$}\\
Search, Llama-3.2-3B & 0.065 & 0.133 & 0.070 & \bst{0.049} & \snd{0.055} & $-2.8$ & $-5.1$ & $-2.5$ & \snd{$-1.5$} & \bst{$-1.1$}\\
Code, Qwen2.5-3B & 0.033 & 0.069 & 0.045 & \bst{0.030} & \snd{0.034} & $-1.4$ & $-2.3$ & $-2.0$ & \bst{$-1.1$} & \snd{$-1.5$}\\
Search, Qwen2.5-7B & 0.045 & 0.115 & 0.061 & \bst{0.035} & \snd{0.036} & $-1.6$ & $-4.3$ & $-2.3$ & \bst{$-1.6$} & \snd{$-2.1$}\\
\bottomrule
\end{tabular}

\caption{\textbf{$\beta-1$ and tail-bin \dpp{} at equal task reward.} Seeds as in Tables~\ref{tab:main} and~\ref{tab:othermodels}; marking as in Table~\ref{tab:main}, comparing S, C, M and TAM for each agent.}
\label{tab:matched}
\end{table*}

\begin{table*}[t]
\centering\small
\renewcommand{\arraystretch}{1.08}
\setlength{\tabcolsep}{4.6pt}
\begin{tabular}{@{}lcccccccccc@{}}
\toprule
& \multicolumn{5}{c}{$\beta-1$\dn} & \multicolumn{5}{c@{}}{\dpp\up}\\
\cmidrule(lr){2-6}\cmidrule(l){7-11}
Agent and model & S & C & M & M-rare & \textbf{TAM} & S & C & M & M-rare & \textbf{TAM}\\
\midrule
Search, Qwen2.5-3B & 0.108 & 0.082 & \snd{0.043} & 0.053 & \bst{0.033} & $-3.0$ & $-3.0$ & \snd{$-1.3$} & $-1.6$ & \bst{$-1.2$}\\
Search, Llama-3.2-3B & 0.119 & 0.093 & \bst{0.053} & \na & \snd{0.056} & $-3.6$ & $-3.7$ & \bst{$-1.7$} & \na & \snd{$-2.4$}\\
Code, Qwen2.5-3B & 0.090 & 0.060 & \bst{0.034} & \na & \snd{0.040} & $-3.1$ & $-2.2$ & \bst{$-1.0$} & \na & \snd{$-1.3$}\\
Search, Qwen2.5-7B & 0.097 & 0.068 & \bst{0.034} & \na & \snd{0.037} & $-3.8$ & $-1.9$ & \bst{$-1.5$} & \na & \bst{$-1.5$}\\
\bottomrule
\end{tabular}

\caption{\textbf{$\beta-1$ and tail-bin \dpp{} at equal distance from the base model.} Seeds as in Tables~\ref{tab:main} and~\ref{tab:othermodels}; \na: not run. Marking as in Table~\ref{tab:main}.}
\label{tab:klmatched}
\end{table*}

\paragraph{Difficulty split.} The base model samples 8 answers to each of 20,000 training questions, which are split by the number of correct answers into easy (5--7) and hard (1--3). Questions with 0 or 8 correct answers have no gradient in GRPO and are used in neither. On easy questions, the 95\% intervals of $\Delta\beta$ relative to C include 0 for both S and TAM ($[-0.036,0.003]$ and $[-0.056,0.001]$).

\paragraph{Word classes of deleted tokens.} Under full deletion, entities and numbers make up 41.5\% of deleted tokens (only 9.8\% of all tokens) and pivot words 8.3\% (only 1.3\% of all tokens; Figure~\ref{fig:wordclass}).

\paragraph{Other controls.} When successes are spared only at the PPO clip, the tail bin on Qwen2.5-3B still falls by 4.7 points and the loss shrinks by only 17\%, so the deletion at the mismatch mask contributes as well. With a weight cap of 1.5, 2 and 5, the tail bin of M falls by 3.9, 1.9 and 2.1 points: too low a cap cancels the improvement. Adding a KL or an entropy bonus to S reduces the loss by 31\% and 29\%.

\begin{table}[!t]
\centering\small
\renewcommand{\arraystretch}{1.08}
\setlength{\tabcolsep}{5pt}
\begin{tabular}{@{}lccc@{}}
\toprule
Setting & Task\up & $\beta-1$\dn & \dpp\up\\
\midrule
\grp{4}{Regularizers added to S}\\
S + KL & 41.8 & \bst{0.125} & \bst{$-3.9$}\\
S + entropy bonus & \bst{42.6} & 0.126 & $-4.0$\\
\addlinespace[2pt]
\grp{4}{Default stack (PPO clipping only, $U=4$)}\\
S0 & 43.1 & 0.203 & $-7.2$\\
\textbf{TAM0} & \bst{43.9} & \bst{0.076} & \bst{$-3.0$}\\
\addlinespace[2pt]
\grp{4}{TAM dose}\\
$U=4$, $s=0$ & 43.3 & 0.054 & $-2.1$\\
$U=1$, $s=4$ & 40.3 & 0.045 & $-1.4$\\
\addlinespace[2pt]
\grp{4}{Single-turn closed-book RL (no tools)}\\
R (reference) & \na & 0.032 & $-1.5$\\
S (delete all) & \na & 0.112 & $-4.1$\\
C (cap all) & \na & \snd{0.061} & \snd{$-1.9$}\\
\textbf{TAM} & \na & \bst{0.036} & \bst{$-0.8$}\\
\addlinespace[2pt]
\grp{4}{Long training (600 steps)}\\
S (delete all) & \bst{45.1} & 0.239 & $-7.9$\\
\textbf{TAM} & 44.7 & \bst{0.075} & \bst{$-3.4$}\\
\bottomrule
\end{tabular}

\caption{\textbf{Results in other training settings} (Qwen2.5-3B search agent, means of 2 seeds; 1 seed for long training). No run collapsed; marking as in Table~\ref{tab:main}. S0 and TAM0 use only PPO clipping and do not correct the training--inference mismatch. Single-turn closed-book RL uses no tools, is trained on known facts disjoint from $\Kz$, and has no task score. At the same points of the dose grid, \dpp{} of S, C and M is $-9.8$, $-4.5$ and $-2.1$ ($U=4$, $s=0$) and $-7.3$, $-4.1$ and $-2.1$ ($U=1$, $s=4$).}
\label{tab:settings}
\end{table}

\paragraph{Results at equal task reward (Table~\ref{tab:matched}).} We take the checkpoint at which the training reward of each arm first reaches the same level. The drops become smaller overall but keep their direction: $\beta$ is higher in S than in C everywhere, and the tail bin falls by 1.4, 2.5, 0.2 and 2.0 points more than in C (in the order of the table). $\Delta\beta$ of TAM relative to C is $-0.031$, $-0.014$, $-0.011$ and $-0.025$, with all 95\% intervals below 0. In the two 3B search models, however, the gap between S and R ($-1.9$ and $-2.2$ points) lies within 2 standard deviations across seeds and does not meet our preset criterion.

\paragraph{Distance from the base model (Table~\ref{tab:klmatched}).} We estimate the KL divergence from the base model on answers to $\Kz$ and bring all arms to the same KL divergence by interpolating distributions. $\beta-1$ is higher in S than in C in all four settings. The tail-bin \dpp{} of the two is about equal in the two 3B search models, while S still falls more in the code agent and the 7B search model. In all four settings, M and TAM have a lower $\beta-1$ and a smaller tail-bin drop than S. On the Qwen2.5-3B search agent, where the two kinds of success are split further, M-rare likewise sharpens less and loses less knowledge.

\paragraph{Public checkpoints.} We build $\Kz$ from the base model of each checkpoint and audit the PPO and GRPO checkpoints of Search-R1 (Qwen2.5 3B--32B and Llama-3.2-3B) and 3 other public search agents, 15 in total. Of these, 14 show both $\beta>1$ and a drop in the tail bin ($\beta$ ranges over 0.95--1.18 and \dpp{} from $-6.1$ to $-0.3$); the exception is the 14B branch of ASearcher ($\beta=0.95$).

\paragraph{Training scale.} Our 200 steps with 64 questions each are far fewer than the original setting of Search-R1, with 512 questions per step and 1005 steps. When training is extended to 600 steps, the tail-bin drop of S grows from 6.0 points at step 200 to 7.9 points (Table~\ref{tab:settings}), so the estimates in the main text may be conservative.

\section{Per-Question Log of a Real Training Run}
\label{app:log}
\paragraph{Setup.} Starting from Qwen3-4B, we train for 309 steps on 4,944 PopQA questions from 16 relations, each used once. Each question is sampled 16 times, and answers that agree with the majority vote receive a reward of 1; empty answers and answers copied from the question do not vote. There are no tools and no ratio-based deletion; the learning rate is $5\times10^{-7}$ and the KL coefficient 0.04. An earlier run did not filter answers copied from the question, and its reward soon settled on repeating entities from the question; it is not used in the analysis. The audit uses another 7,000 PopQA facts that do not overlap with the training questions: each is sampled 16 times before and 8 times after training, with one greedy decoding each. The 977 facts answered correctly at least 2 of 16 times before training count as known facts.

\begin{table*}[t]
\renewcommand{\thetable}{F1}%
\centering\small
\renewcommand{\arraystretch}{1.08}
\setlength{\tabcolsep}{7pt}
\begin{tabular}{@{}lccccccc@{}}
\toprule
Setting & \makecell{$\beta-1$\\of S} & \makecell{Spare rare\\only, $\Delta$} & \makecell{Spare confident\\only, $\Delta$} & M, $\Delta$ & \makecell{Share of\\tokens} & \makecell{Share of\\the gain} & \makecell{Matched\\ratio}\\
\midrule
Default & 0.396 & $-0.030$ & $-0.016$ & $-0.044$ & 24\% & 65\% & 6.3 [5.1, 8.6]\\
Hard questions only & 0.282 & $-0.030$ & $-0.022$ & $-0.048$ & 16\% & 59\% & 6.8 [5.7, 9.0]\\
Noise $\sigma=0.3$ & 0.395 & $-0.057$ & $-0.029$ & $-0.077$ & 18\% & 68\% & 8.7 [6.8, 11.7]\\
Learning rate $3\times10^{-5}$ & 0.698 & $-0.063$ & $-0.023$ & $-0.083$ & 29\% & 74\% & 6.6 [4.6, 10.8]\\
\bottomrule
\end{tabular}

\caption{\textbf{With equally many spared success tokens, rare successes do several times as much as confident ones.} $\Delta$ is the difference in $\beta-1$ between each arm and S, lower is better, and brackets give 95\% intervals; each setting has 32 paired runs. The shares of tokens and of the gain are those of rare successes among the success tokens that M spares and in the improvement of M. The matched ratio is the improvement from rare successes relative to that from confident ones when both arms spare equally many tokens in every mini-batch.}
\label{tab:toy}
\end{table*}

\paragraph{Pushes and changes.} The push of a training question on its majority answer is $\sqrt{p(1-p)}$, where $p$ is its vote share; this is proportional to the within-group advantage in GRPO. For each known fact, we use the training questions of the same relation to compute the total push that rewards the correct answer minus the total push that rewards its most common wrong answer, and compare it with the change in accuracy. Of the 494 facts whose correct answer receives more push, 85\% rise; of the 95 whose most common wrong answer receives more, 61\% fall; of the 388 where neither receives any, 60\% rise. After subtracting the mean of each relation, the correlation is still 0.23 (95\% interval $[0.17,0.29]$), against 0.03 ($[-0.03,0.09]$) for pushes from other relations. After training, each of the 16 relations leans toward its own most rewarded answer, and the more concentrated the reward, the stronger the lean (Spearman correlation 0.91), while the same answer makes up no more than 0.5\% in other relations (Figure~\ref{fig:transfer}c).

\paragraph{What it shows.} The reward is a majority vote rather than the gold answer, later answers concentrate on a few, and the program stopped after one epoch on a preset alarm; there is no deletion either. The log therefore shows only that updates reach untrained questions according to similarity. It cannot show how much deletion costs, and it is not suited to comparing unpopular with popular facts: accuracy on the 58 known facts of the three film relations falls from 34\% to 14\%, whereas it rises from 42\% to 73\% on the other relations.

\section{Small-Model Experiments}
\label{app:toy}
\paragraph{Setup.} The small model is a two-layer Transformer (width 128, about 0.67M parameters) whose output layer has the same form as that of Qwen2.5 (RMSNorm, no bias); answers are single tokens. The pretraining corpus has 3,000 entities and 4 relations with 40 answers each. Answer frequencies follow a Zipf distribution, 15\% of the mentions are wrong, and entity popularity in the corpus is log-uniform. We then run GRPO on half of the entities and two relations: $G=8$, 64 questions per step, 200 steps, $U=2$, learning rate $10^{-5}$, ratio window $[0.8,1.25]$, $\wmax=2$, with logit noise of standard deviation $\sigma=0.2$ to simulate training--inference mismatch. The audit uses another prompt format and asks, closed-book, about the other half of the entities, which are never trained; it counts only facts that the base model answers correctly with probability at least 2/64. The two kinds of success are divided as in the main text, by the sign of $v=\log\pold+\Hold$. Each setting has 8 pretraining worlds with 4 seeds each; intervals resample worlds first and then seeds within worlds.

\paragraph{Results.} In the default setting, $\beta-1$ is 0.396 in S (Table~\ref{tab:toy}), 0.366 when only rare successes are spared, 0.380 when only confident ones are spared, and 0.352 in M, which spares both; the improvements of the two halves add up to 0.046, close to 0.044 in M. In all 32 paired runs both halves are below S, and at matched counts rare successes also improve more every time; the same holds in the other three settings. $\beta$ in TAM is slightly higher than in M in all four settings (0.361 in the default setting).

\paragraph{Scope.} In the small model only 15\% of deleted tokens come from successes, and S is even slightly better than C ($\beta-1$ of 0.396 against 0.414), unlike in the search agent. We therefore use it only to compare the two kinds of success, not to estimate the overall effect of deletion. Confident successes slightly reduce sharpening both here and at 3B, whereas Proposition~\ref{prop:entropy} says that on trained questions they act the other way: its direction cannot be carried over to questions that were never trained, which is also why the main text draws conclusions only about low-probability tokens.

\section{Extended Related Work}
\label{app:related}
\paragraph{Model collapse and narrowing under RL.} Recursive training on self-generated data loses the tails first \citep{shumailov2024,dohmatob2024}, and accumulating real data avoids this \citep{gerstgrasser2024,kazdan2025}. RLVR falls below the base model in pass@$k$ at large $k$ \citep{yue2025}, and RLHF reduces output diversity \citep{kirk2024}; online RL forgets less than supervised fine-tuning \citep{shenfeld2026,chen2026} but still forgets solved problems \citep{qin2026}. Updates also spread across questions: fine-tuning on new facts damages similar old facts \citep{kaplan2026}, and sampling bias in RL spreads along semantically close questions \citep{fan2026}. None of this work traces the loss to deletion.

\paragraph{Off-policy correction and entropy control.} Training--inference mismatch has been diagnosed as hidden off-policy training and a source of collapse \citep{yao2025,liu2025}. Corrections include TIS, IcePop \citep{lingteam2025}, sequence masking \citep{vonwerra2020} and OPSM \citep{deepseekai2025}; OPSM, ASPO \citep{wang2025importan} and \citet{park2025} already treat successes and failures differently. It is known that upper clipping holds back low-probability exploratory tokens \citep{yu2025,zhao2026}, and formulas exist for how a single token changes the entropy of the trained state \citep{cui2025,hao2026}. These works look at stability, reasoning scores or entropy; we show which deleted tokens harm knowledge that was never trained, and measure that harm directly.

\paragraph{Agents and knowledge.} Agents trained with tools over-rely on them \citep{qian2025,wang2025}, RL may raise hallucination rates \citep{song2025}, and training data change how much an agent relies on its own memory \citep{kabra2026}. Another line of work turns tokens returned by the environment back into training targets \citep{shrivastava2026,lu2026}, so that the real world starts to demonstrate as well; it is complementary to ours.

\end{document}